\documentclass[11pt,letterpaper]{article}
\usepackage[T1]{fontenc}
\usepackage{times}
\usepackage[margin=1in]{geometry}
\usepackage{graphicx}
\usepackage{amsmath,amssymb,booktabs}
\usepackage[numbers,sort&compress]{natbib}
\usepackage[font=small,labelsep=period]{caption}
\usepackage{xcolor}
\usepackage{xurl}
\definecolor{linkblue}{HTML}{215E91}
\usepackage[colorlinks,allcolors=linkblue]{hyperref}
\hypersetup{
  pdftitle={Eliciting Visual Reasoning in Vision-Language Agents for Building Damage Assessment},
  pdfauthor={Tan Shu, Yuanxin Ye, Yao Zheng}
}
\title{Eliciting Visual Reasoning in Vision-Language Agents\\for Building Damage Assessment}
\author{Tan Shu, Yuanxin Ye\thanks{Corresponding author: \href{mailto:yeyuanxin@home.swjtu.edu.cn}{\nolinkurl{yeyuanxin@home.swjtu.edu.cn}}}, and Yao Zheng\\[3pt]
  \normalsize Southwest Jiaotong University, China}
\date{}
\begin{document}
\maketitle
\raggedbottom

\begin{abstract}
Building damage assessment is critical to disaster response. Agents driven by vision-language models (VLMs) can autonomously orchestrate perception, reasoning, and tool use, offering greater flexibility than single-purpose algorithms. However, general-purpose visual agents and remote-sensing agents still suffer from generalization bottlenecks when applied to high-resolution disaster imagery: they often lack damage-specific knowledge and struggle to distinguish genuine damage from spurious changes caused by seasonal variation, illumination, and image misregistration. We propose EliA, a vision-language agent that elicits visual reasoning for building damage assessment. EliA integrates three complementary mechanisms. First, a Building-Damage Visual-Language Knowledge Base (BDVL-KB) aligns damage-specific domain knowledge with representative visual exemplars of damaged buildings, overcoming the limitations of text-only knowledge bases. Second, progressive dynamic visual capture and four-stage evidence reasoning mitigate the loss of fine-grained semantic information during VLM encoding of high-resolution imagery. Third, a VLM counterfactual verification mechanism uses frozen DINOv3 representations to compute prototype support distributions and cross-check VLM confidence, eliciting the model's reasoning ability. Without training or fine-tuning either the VLM or its visual tools, EliA achieves building localization F1 scores of 0.751 and 0.853 and overall F1 scores of 0.559 and 0.614 on xBD and RescueNet datasets, respectively, outperforming existing agent baselines. EliA provides an evidence-driven, interpretable, and extensible agentic framework for building damage assessment from high-resolution remote-sensing imagery.
\end{abstract}

\section{Introduction}
\label{sec:intro}

Following natural disasters such as earthquakes, floods, and hurricanes, rapidly and accurately localizing buildings and assessing fine-grained damage grades from high-resolution optical satellite or unmanned aerial vehicle (UAV) imagery is essential for allocating emergency resources, prioritizing rescue operations, and planning recovery~\cite{ref01,ref02,ref03,ref04,ref05}. Nevertheless, the structural complexity of disaster scenes, environmental confounders, and time-critical response requirements pose substantial challenges to conventional deep learning models.

Recent advances in vision-language models (VLMs) and large language models (LLMs) have introduced a new paradigm: agentic systems that integrate perception, reasoning, and tool orchestration within an iterative loop. Unlike static neural networks, VLM-driven agents---such as VisProg~\cite{ref06} and ViperGPT~\cite{ref07} in general vision, as well as RS-Agent~\cite{ref08} and Change-Agent~\cite{ref09} in remote sensing---decompose complex queries into structured reasoning steps, invoke external perception tools (e.g., segmentation models and feature extractors), and iteratively refine predictions. These capabilities suggest their potential for training-free disaster damage assessment.

Despite this promise, existing general-purpose and remote-sensing VLM agents confront two fundamental challenges when deployed on high-resolution post-disaster imagery: (1) Domain knowledge deficit: pre-trained predominantly on natural scenes, general VLMs lack specialized engineering knowledge of structural damage patterns. Consequently, they struggle to disentangle genuine structural destruction from spurious changes induced by seasonal phenology, shadow displacement, or atmospheric variations, leading to unreliable damage grading. (2) Semantic loss from token compression: standard VLM visual encoders impose extreme spatial compression on high-resolution inputs; for instance, a typical 2048$\times$2048 image (approximately 4.2 million RGB pixels) is downsampled into merely a few hundred visual tokens. As a result, decisive fine-grained cues in UAV imagery---such as localized roof collapse and scattered debris---as well as small building footprints in satellite imagery can become difficult to resolve after encoding, preventing VLMs from discerning subtle inter-class boundaries.

To overcome these limitations, we propose EliA, a vision-language agent specifically designed for building damage assessment. Rather than retraining or fine-tuning VLMs or visual encoders, EliA incorporates three synergistic mechanisms to elicit latent visual reasoning within frozen foundation models:

\noindent (1) We construct a Building-Damage Visual--Language Knowledge Base (BDVL-KB) that anchors abstract domain discrimination rules in concrete visual prototypes, providing the VLM with a grounded multimodal reference frame beyond text-only retrieval.

\noindent (2) We propose progressive dynamic visual capture and a four-stage structured evidence reasoning chain, mitigating fine-grained semantic loss caused by heavy visual encoding compression.

\noindent (3) We introduce a VLM counterfactual verification mechanism that uses frozen DINOv3~\cite{ref10} representations to cross-check VLM judgments and trigger targeted review via counterfactual hypothesis testing, effectively suppressing false predictions induced by representation collapse.

On xBD~\cite{ref01} and RescueNet~\cite{ref02}, EliA outperforms the evaluated agent baselines with all model weights frozen.

\section{Related Work}
\label{sec:related}

\subsection{Building Damage Assessment and VLMs}
\label{sec:related_bda}

Remote sensing building damage assessment (BDA) jointly addresses building localization and multi-grade damage classification from uni- or bi-temporal high-resolution imagery. Early deep learning methods such as BDANet~\cite{ref11} and ChangeOS~\cite{ref12} introduced cross-directional attention U-Nets for bi-temporal fusion and object-based semantic change detection to enforce building-level consistency, while HRTBDA~\cite{ref13} and ADSFNet~\cite{ref14} incorporated multi-scale Transformers and cross-modal state-space modules to strengthen global context modeling. Concurrently, inspired by CLIP~\cite{ref15}, remote sensing VLMs have evolved from captioning and VQA toward instruction-tuned foundation models: RSGPT~\cite{ref16} and GeoChat~\cite{ref17} pioneered multi-turn dialogue and region-level visual grounding; LHRS-Bot~\cite{ref18}, SkySenseGPT~\cite{ref19}, and GeoPixel~\cite{ref20} introduced multi-level vision-language alignment and pixel grounding; and EarthGPT~\cite{ref21} and ChangeCLIP~\cite{ref22} extended comprehension to multi-sensor imagery and bi-temporal change captioning. Nevertheless, both paradigms face operational limitations: supervised specialist networks rely heavily on static in-distribution training data and degrade under unseen disaster types, diverse architectures, or missing pre-disaster references, whereas remote sensing VLMs compress multi-megapixel inputs into a few hundred tokens, losing fine-grained local cues. EliA addresses these bottlenecks via progressive dynamic visual capture and four-stage structured evidence reasoning with zero weight updates.

\subsection{Visual Reasoning and Remote Sensing Agents}
\label{sec:related_agents}

LLM-based agents extend static multimodal models into active perception systems through autonomous task planning, external tool scheduling, and environmental feedback loops. In general computer vision, VisProg~\cite{ref06} and ViperGPT~\cite{ref07} pioneered neuro-symbolic visual programming by synthesizing Python code to compose visual modules; V*~\cite{ref23} introduced heuristic visual search to localize small targets in high-resolution images; and recently, Perception Programs (P$^2$)~\cite{ref24} demonstrated that reformulating dense pixel outputs from vision tools---such as monocular depth estimation (Depth Anything V2~\cite{ref25}), optical flow (RAFT~\cite{ref26}), or feature matching (LoFTR~\cite{ref27}; DIFT~\cite{ref28})---into language-native structured cues improves zero-shot reasoning in MLLMs. In remote sensing, agents have similarly progressed from vertical expert systems to general-purpose frameworks: Tree-GPT~\cite{ref29} and Change-Agent~\cite{ref09} tailored workflows for forestry parameter inversion and interactive change interpretation, whereas RS-ChatGPT~\cite{ref30}, RS-Agent~\cite{ref08}, and the evaluation benchmark ThinkGeo~\cite{ref31} chained LLM controllers with image restoration (SwinIR~\cite{ref32}; Restormer~\cite{ref33}), self-supervised visual representations (DINOv2~\cite{ref34}; DINOv3~\cite{ref10}), and promptable segmentation models (SAM 2~\cite{ref35}; SAM 3~\cite{ref36}). However, when directly applied to building damage assessment, most baselines rely on generic one-way ReAct tool-calling loops that lack specialized cognitive structures for evaluating physical damage evidence. By incorporating frozen DINOv3 representations to drive VLM counterfactual verification and orchestrating SAM 3 for dual-stage collaborative segmentation, EliA establishes a tight closed-loop coupling between high-level semantic reasoning and low-level visual tools.

\subsection{Domain Knowledge and Multimodal Retrieval}
\label{sec:related_rag}

Retrieval-Augmented Generation (RAG)~\cite{ref37} addresses domain knowledge deficits in LLMs without costly retraining, yet standard text retrieval frequently falters on multi-hop constraints or complex technical criteria. Recent graph-indexed approaches (GraphRAG~\cite{ref38}; LightRAG~\cite{ref39}) model entity relations, and RS-Agent~\cite{ref08} proposed DualRAG to weight global query semantics against decomposed remote sensing keywords for more complete textual recall. However, building damage assessment relies on fine-grained visual-geometric discrimination, where text-only RAG faces a fundamental cross-modal alignment gap: textual criteria correspond to vastly different overhead textures and geometric distortions across disaster types and building styles, leaving VLMs without a calibrated visual reference frame. EliA bridges this gap via the Building-Damage Visual--Language Knowledge Base (BDVL-KB), pairing observability-grounded discrimination rules with damaged building exemplars indexed in the frozen DINOv3 feature space. It supplies both multimodal in-context demonstrations and domain rules during inference.

\section{EliA Framework}
\label{sec:framework}

\subsection{Overall Architecture}
\label{sec:architecture}

\begin{figure}[tbp]
\centering
\includegraphics[width=\linewidth]{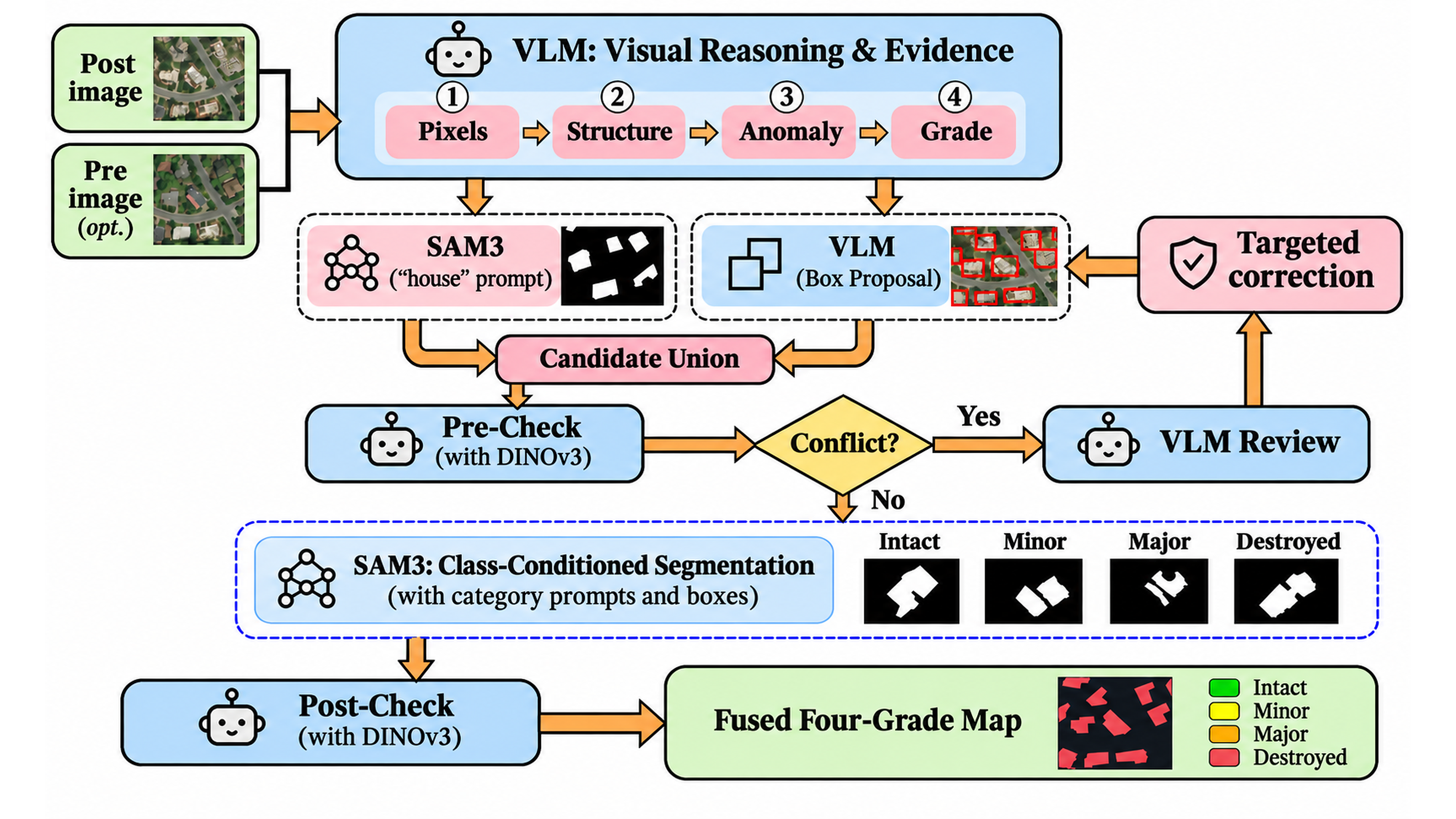}
\caption{Overall architecture of the EliA building damage assessment agent.}
\label{fig:architecture}
\end{figure}

We propose EliA, a training-free building damage assessment agent governed by a VLM central controller operating under a closed-loop Plan--Reason--Execute--Verify mechanism (Figure~\ref{fig:architecture}). Receiving a post-disaster image alongside an optional pre-disaster image, EliA coordinates domain knowledge, visual prototypes, and multi-source perception tools to generate a pixel-level four-grade damage map and an auditable chain of interpretation evidence.

\smallskip
\noindent \textbf{Central Controller and Closed-Loop Regulation.} The central controller coordinates the full task while maintaining a shared working state (candidate locations, damage grades, confidence scores, and tool feedback) across four stages: in the \emph{Planning} stage, it inspects temporal modality and image quality to schedule knowledge retrieval, local observation, and pre-processing; in the \emph{Reasoning} stage, it synthesizes global disaster context, building geometry, and anomaly evidence into candidate locations and initial grades; in the \emph{Execution} stage, it translates analytical decisions into tool calls and class-conditioned segmentation prompts; and in the \emph{Verification} stage, it cross-checks consistency among candidate boxes, feature-space evidence, and masks, triggering visual review and targeted correction on disputed regions.

\smallskip
\noindent \textbf{Coordination of Three Core Mechanisms.} The loop combines BDVL-KB retrieval (Section~\ref{sec:knowledge_base}), progressive dynamic visual capture and four-stage structured evidence reasoning (Section~\ref{sec:progressive_capture}), and VLM counterfactual verification (Section~\ref{sec:verification}). BDVL-KB supplies domain rules and visual exemplars; active observation and structured reasoning produce graded candidate boxes. Before class-conditioned segmentation, prototype--VLM disagreements trigger targeted review (Pre-Check and VLM Review) to refine candidate extents or damage grades.

\smallskip
\noindent \textbf{Tool Orchestration and Two-Stage SAM 3~\cite{ref36} Segmentation.} Because SAM 3 excels at geometric boundary delineation but lacks intrinsic damage semantics, EliA adopts a dual-stage scheduling strategy: prior to verification, SAM 3 discovers building candidates across the full scene using a generic prompt (' house'), which are merged with VLM box proposals via Candidate Union to recover omitted structures; following Pre-Check and targeted correction, SAM 3 receives category-specific prompts alongside validated boxes to execute Class-Conditioned Segmentation. Throughout this pipeline, frozen DINOv3~\cite{ref10} supports exemplar retrieval and Pre-/Post-Check verification, while auxiliary tools---including image restoration (SwinIR-S $\times$2~\cite{ref32}, Restormer~\cite{ref33}), bi-temporal registration and matching (LightGlue~\cite{ref40}, LoFTR~\cite{ref27}, DIFT~\cite{ref28}), 3D depth/edge operators (Depth Anything V2~\cite{ref25}), and open-vocabulary detection or specialist grading branches (LLMDet~\cite{ref41}, ChangeMamba~\cite{ref42})---are invoked on demand. Finally, Post-Check audits raw imagery, candidate evidence, and masks before fusing them into a unified four-grade damage map.

\subsection{Building-Damage Visual--Language Knowledge Base}
\label{sec:knowledge_base}

\begin{figure}[tbp]
\centering
\includegraphics[width=\linewidth]{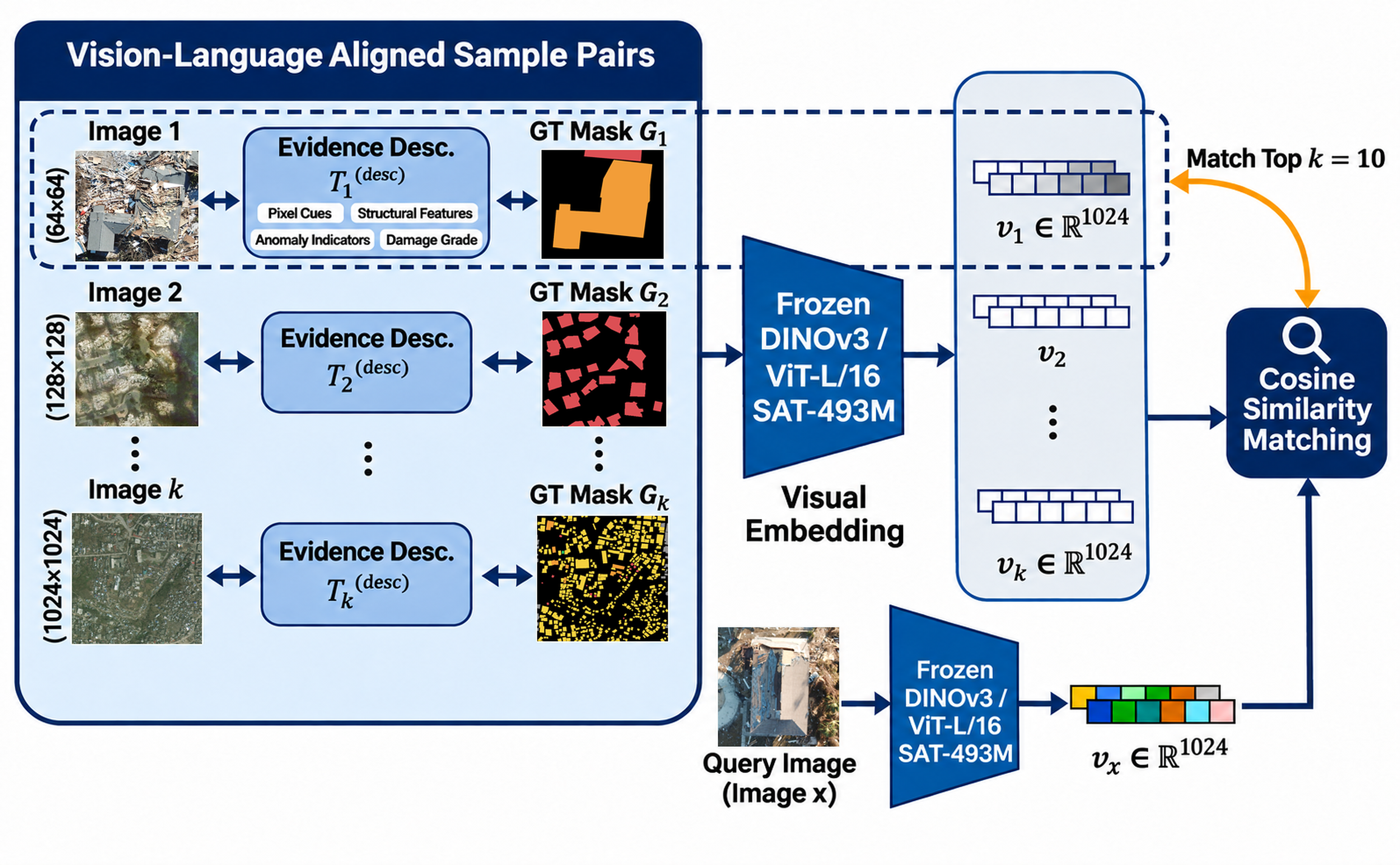}
\caption{Architecture of the Building-Damage Visual--Language Knowledge Base (BDVL-KB) and prototype retrieval mechanism.}
\label{fig:knowledge_base}
\end{figure}

Because purely verbal descriptions cannot establish an exact mapping from abstract engineering concepts to pixel textures within a VLM, we construct the Building-Damage Visual--Language Knowledge Base (BDVL-KB), covering typical disaster scenarios across hurricanes, tornadoes, floods, earthquakes, tsunamis, and wildfires from both satellite and UAV platforms (Figure~\ref{fig:knowledge_base}). By explicitly aligning visual prototypes with structured language annotations, BDVL-KB comprises two complementary components: visual--language aligned sample pairs and structured domain knowledge.

\smallskip
\noindent \textbf{Visual--Language Aligned Sample Pairs.} BDVL-KB contains 1,024 human-verified sample pairs, each comprising "representative damaged image \(I_{k}\) --- structured evidence description \(T_{k}^{desc}\) --- four-grade damage ground truth \(G_{k}\)," paired with an L2-normalized feature vector \(v_{k}\) $\in$ \({\mathbb{R}}^{1024}\) computed offline using frozen DINOv3~\cite{ref10} ViT-L/16 (SAT-493M). Each text annotation characterizes four dimensions: pixel cues (color and texture), structural features (building geometry and roof integrity), anomaly indicators (collapsed regions and debris), and damage grade with confidence rationale.

The sample pool is curated from official training splits and self-collected post-disaster imagery: (1) bi-temporal optical satellite datasets (xBD~\cite{ref01} and BRIGHT~\cite{ref49}) covering earthquakes, tsunamis, wildfires, and floods; and (2) uni-temporal UAV datasets (RescueNet~\cite{ref02}, FloodNet~\cite{ref50}, and aerial surveys) covering hurricanes, typhoons/floods, and mountainous earthquake sites. Raw annotations are unified into the four-grade xView2 standard~\cite{ref01} (No Damage, Minor Damage, Major Damage, and Destroyed) and deduplicated via geographic coordinates and tile hashing to ensure zero spatial overlap with Section~\ref{sec:experiments} evaluation splits. BDVL-KB spans three orthogonal dimensions: (i) spatial scale, encompassing local building close-ups (64$\times$64 to 256$\times$256 pixels) and neighborhood contexts (1024$\times$1024 pixels); (ii) temporal modality (uni- and bi-temporal); and (iii) balanced coverage across all four damage grades. Curation enforces a three-step protocol of "schema-constrained generation --- double-blind expert verification --- hard-case replacement": initial four-dimensional drafts generated from ground-truth masks via a multimodal foundation model are independently cross-checked by two remote sensing interpreters against the raw imagery and masks to remove severely occluded crops, rectify hallucinated descriptions, and standardize boundary terminology (e.g., surface shingle peeling vs. localized truss collapse), retaining only doubly approved entries.

\smallskip
\noindent \textbf{Structured Disaster Damage Domain Knowledge.} Beyond image--text exemplars, BDVL-KB encodes two classes of rule-based knowledge. Damage discrimination rules define verifiable boundary conditions between adjacent grades paired with pseudo-change exclusion guidelines (characterizing seasonal vegetation shifts, shadow displacement, and geometric misregistration) to separate genuine structural damage from environmental variation. Sensor adaptation rules characterize material reflectance across optical configurations and feature scaling with ground sampling distance (GSD) for stability under domain shift. During inference, relevant rules are retrieved via RAG~\cite{ref37} based on sensor type, temporal modality, image quality, and the current diagnostic task.

\smallskip
\noindent \textbf{Exemplar Retrieval Mechanism.} At inference time, BDVL-KB is queried via frozen DINOv3~\cite{ref10} feature matching. For a query image \(I_{q}\) (using the post-disaster image for bi-temporal inputs), the frozen DINOv3 encoder \(f_{D}\) extracts an L2-normalized global feature vector:

\begin{equation}
\begin{aligned}
v_q &= \frac{f_D(I_q)}{\|f_D(I_q)\|_2},\\
v_i &= \frac{f_D(I_i)}{\|f_D(I_i)\|_2},\quad i=1,\ldots,N
\end{aligned}\label{eq:embedding}
\end{equation}

\noindent where N = 1,024 and \(v_{i}\) denotes the offline pre-computed sample embedding (\(v_{q}\), \(v_{i}\) $\in$ \({\mathbb{R}}^{1024}\) with ViT-L/16). Query--sample relevance is measured by cosine similarity:

\begin{equation}
s_i = \operatorname{sim}(I_q,I_i) = v_q^\top v_i\label{eq:similarity}
\end{equation}

To simultaneously preserve visual relevance and ensure full coverage across damage grades, we formulate retrieval as a class-coverage-constrained subset selection problem:

\begin{equation}
\begin{aligned}
S_q^\ast &= \arg\max_{S\subseteq\{1,\ldots,N\}} \sum_{i\in S}s_i\\
\text{subject to}\quad |S|&=10,\quad
\sum_{i\in S}\mathbf{1}[G_i=c]\geq 1,\quad
\forall c\in\{1,2,3,4\}
\end{aligned}\label{eq:retrieval}
\end{equation}

\noindent where \(G_{i}\) is the ground-truth grade of sample i and 1{[}·{]} is the indicator function, guaranteeing all four damage levels are represented. The system then retrieves the corresponding images, evidence descriptions, and grade labels:

\begin{equation}
E_q = \{(I_i,T_i^{\mathrm{desc}},G_i): i\in S_q^\ast\}\label{eq:retrieved_set}
\end{equation}

\noindent and assembles them alongside the query image and RAG-retrieved domain rules into the VLM prompt context for training-free few-shot inference, equipping EliA with domain-specific visual grounding.

\subsection{Progressive Visual Capture and Evidence Reasoning}
\label{sec:progressive_capture}

Because single-pass visual encoding compresses multi-megapixel post-disaster scenes into a few hundred tokens and obscures fine-grained damage details, EliA couples progressive dynamic visual capture with four-stage structured evidence reasoning, reformulating damage assessment into a closed-loop process of coarse-to-fine observation and bottom-up evidence verification.

\smallskip
\noindent \textbf{Global Scene Prior.} The VLM first inspects the full image across available temporal phases to output the scene type, visible disaster indicators, affected area distribution, image quality constraints, and candidate regions requiring closer inspection. It jointly observes \(I_{pre}\) and \(I_{post}\) in bi-temporal settings (recording structural changes alongside potential misregistration, seasonal, shadow, or off-nadir artifacts) or characterizes post-disaster structures in uni-temporal settings, serving strictly to prioritize search and verification schedules rather than directly grading individual buildings.

\smallskip
\noindent \textbf{Coordinate-Guided Progressive Dynamic Visual Capture.} Triggered by low candidate confidence, adjacent-grade confusion, insufficient local evidence, or inter-tool disagreement, the controller directs the VLM to inspect suspected regions or ambiguous boundaries by specifying raw image coordinates and targeted diagnostic queries. Inspired by active visual search (V*~\cite{ref23}) and foveated fixation mechanisms (Seeing More with Less~\cite{ref43}), EliA constructs a four-level resolution pyramid that dynamically allocates visual focus according to diagnostic uncertainty: Level 0 (full scene L) captures disaster type and candidate regions; Level 1 (suspected neighborhoods, L/4, e.g., 512$^2$) filters out water bodies, cloud/haze, and seasonal confounders; Level 2 (individual buildings, L/16, e.g., 128$^2$) resolves roof continuity and localized collapse; and Level 3 (critical patches, L/32, e.g., 64$^2$) is activated on demand when Minor/Major boundaries are ambiguous or cross-modal conflicts arise. All local crops are paired with their spatial coordinates alongside the full image to alleviate fine-grained semantic loss under a finite token budget.

\smallskip
\noindent \textbf{Four-Stage Structured Evidence Reasoning.} Using multi-scale visual representations, EliA prevents unsupported leaps in single-step inference by formulating interpretation as a chained conditional generation process over four ordered evidence states---scene-level pixel cues \(E_{1}\), instance structural identification \(E_{2,i}\), anomaly and counter-evidence analysis \(E_{3,i}\), and final damage adjudication \(E_{4,i}\)---within a unified structured JSON schema:

\begin{equation}
\label{eq:evidence_chain}
\begin{gathered}
P(E_1,E_{2,i},E_{3,i},E_{4,i}\mid X,K_{\mathrm{BDVL}})\\
\begin{aligned}
={}&P(E_1\mid X,K_{\mathrm{BDVL}})\\
&\times P(E_{2,i}\mid E_1,X,K_{\mathrm{BDVL}})\\
&\times P(E_{3,i}\mid E_1,E_{2,i},X,K_{\mathrm{BDVL}})\\
&\times P(E_{4,i}\mid E_1,E_{2,i},E_{3,i},\\
&\qquad X,K_{\mathrm{BDVL}})
\end{aligned}
\end{gathered}
\end{equation}

In stages \(E_{1}\) and \(E_{2,i}\), the model extracts global radiometric, illumination/shadow, disaster-footprint, and occlusion constraints from multi-scale imagery X and BDVL-KB context to establish scene-level pixel cues \(E_{1}\); conditioned on this prior, it searches for intact buildings, damaged roofs, and ruin footprints to output structural cues and bounding boxes \(E_{2,i}\) = (\(b_{i}\), \(s_{i}\)), projecting coordinates to the native canvas for boundary validation and triggering closed-loop VLM geometric deduplication when inter-box overlap exceeds 25\%. In stages \(E_{3,i}\) and \(E_{4,i}\), EliA conducts dialectical verification: while quantifying positive damage indicators (such as roof geometric deviation and visible breach area) in \(E_{3,i}\), it simultaneously records counter-evidence to explicitly test whether local anomalies stem from cast shadows, material specular glare, or bi-temporal registration parallax. Finally, in \(E_{4,i}\) = (\(y_{i}^{V}\), \(c_{i}^{V}\)), the agent synthesizes positive/counter-evidence with BDVL-KB criteria to output a four-grade damage judgment \(y_{i}^{V} \in \{1,2,3,4\}\) and VLM confidence \(c_{i}^{V} \in [0,1]\) for each candidate box \(b_{i}\), yielding a traceable white-box reasoning trajectory.

\subsection{VLM Counterfactual Verification}
\label{sec:verification}

When processing compressed visual tokens, VLMs are easily dominated by language priors and exhibit overconfidence along ambiguous boundaries such as Minor versus Major Damage. EliA counters this via a prototype-evidence-driven verification mechanism that computes a class support distribution from BDVL-KB prototypes in frozen DINOv3 space, flags candidates requiring review by comparing VLM confidence with prototype support, and conducts image-grounded counterfactual hypothesis testing.

For each geometrically validated candidate box \(b_{i}\), the system crops a context-preserving local view \(x_{i}\) from the raw post-disaster image and extracts an L2-normalized feature vector using the frozen DINOv3 encoder \(f_{D}\):

\begin{equation}
v_i = \frac{f_D(x_i)}{\|f_D(x_i)\|_2}\label{eq:instance_embedding}
\end{equation}

Let \(B_{c}\) denote the set of grade-c prototypes in BDVL-KB. From each class c, the system selects the m = 3 nearest prototypes to \(v_{i}\) by cosine similarity, forming \(P_{i,c}\), and computes the mean similarity:

\begin{equation}
a_{i,c} = \frac{1}{|P_{i,c}|}\sum_{k\in P_{i,c}}v_i^\top v_k,\quad c\in\{1,2,3,4\}\label{eq:prototype_similarity}
\end{equation}

Averaging top-m nearest neighbors per class avoids class-count bias. Temperature-scaled softmax normalization is then applied to obtain the prototype class support distribution:

\begin{equation}
q_i^D(c) = \frac{\exp(a_{i,c}/\gamma)}{\sum_{c'=1}^{4}\exp(a_{i,c'}/\gamma)},\quad \gamma=0.07
\label{eq:prototype_support}
\end{equation}

\noindent defining the feature-space candidate grade and support strength as:

\begin{equation}
\begin{aligned}
y_i^D &= \arg\max_c q_i^D(c),\\
c_i^D &= \max_c q_i^D(c)
\end{aligned}\label{eq:prototype_grade}
\end{equation}

Here, \(q_{i}^{D}\) characterizes relative prototype support across the four grades and \(c_{i}^{D}\) measures distribution concentration (with temperature $\gamma$ controlling sharpness), providing retrieval evidence rather than calibrated damage probabilities.

\smallskip
\noindent \textbf{Disagreement-Driven Confidence Gating.} Denoting the four-stage VLM judgment as (\(y_{i}^{V}\), \(c_{i}^{V}\)), where \(c_{i}^{V}\) is the VLM confidence, the system jointly evaluates cross-modal label agreement and support strength to determine verification demand:

\begin{figure}[tbp]
\centering
\includegraphics[width=\linewidth]{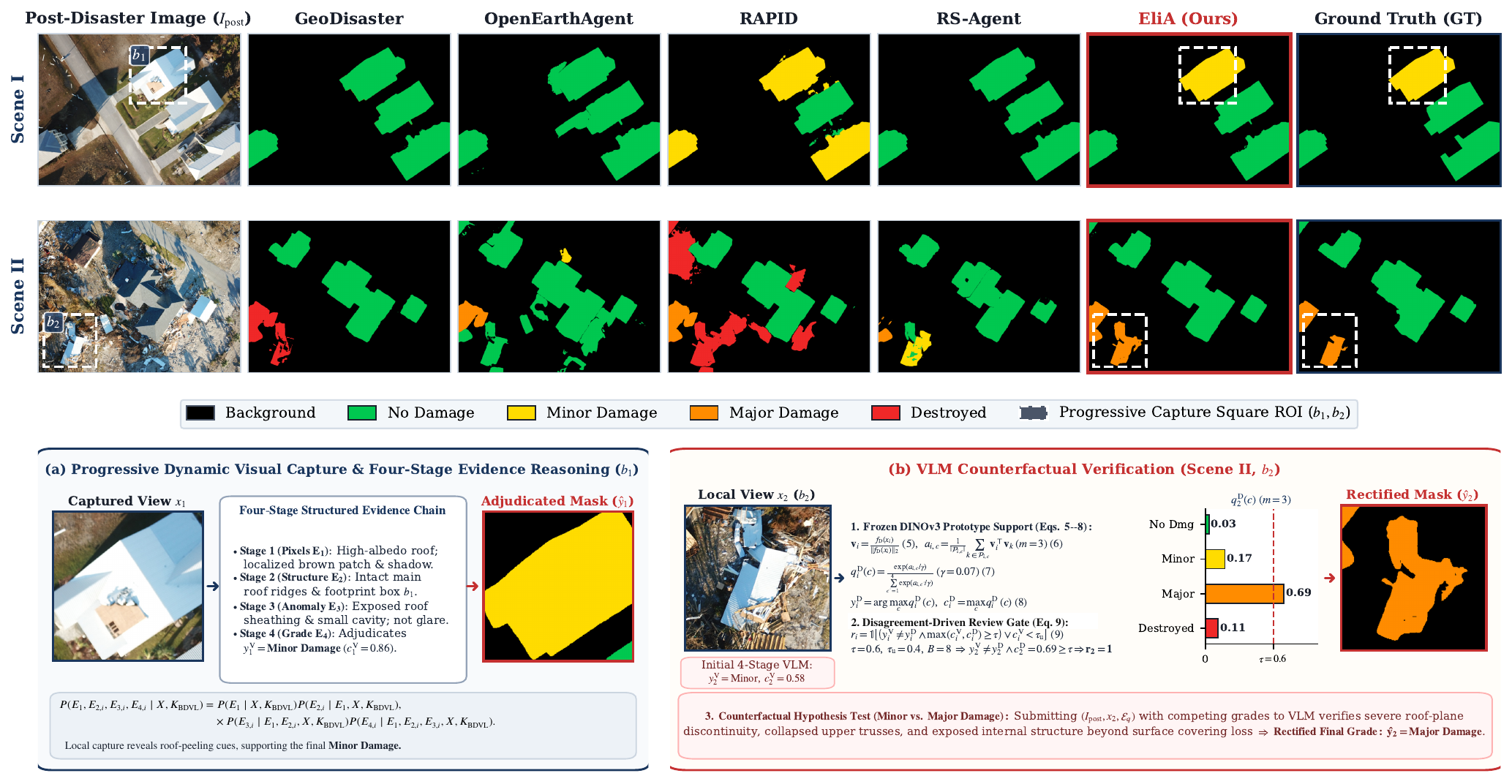}
\caption{Qualitative comparison of building damage segmentation and visual reasoning. (Top) Four-grade pixel-level predictions from the baselines and EliA, with Ground Truth (GT); white dashed squares mark regions \(b_1\) and \(b_2\) for local observation. (a) For \(b_1\), four-stage structured evidence reasoning (Pixels $\rightarrow$ Structure $\rightarrow$ Anomaly $\rightarrow$ Grade; \(E_1\rightarrow E_4\)) identifies Minor Damage from exposed wooden roof sheathing and intact ridges. (b) For \(b_2\), disagreement between the initial Minor Damage judgment and DINOv3 Major Damage prototype support triggers VLM counterfactual verification (\(r_2=1\)). Roof-plane discontinuity, collapsed trusses, and internal structural exposure support correction to Major Damage for subsequent class-conditioned segmentation.}
\label{fig:qualitative}
\end{figure}

\begin{equation}
\begin{aligned}
r_i = \mathbf{1}\big[&
(y_i^V\neq y_i^D \land \max(c_i^V,c_i^D)\geq\tau)\\
&\lor c_i^V<\tau_u\big]
\end{aligned}\label{eq:review_gate}
\end{equation}

\noindent where $\tau$ = 0.6 and \(\tau_{u}\) = 0.4 denote the disagreement and low-confidence thresholds. Initial VLM judgments are retained when both modalities agree (\(y_{i}^{V}\) = \(y_{i}^{D}\)) with \(c_{i}^{V}\) $\geq$ \(\tau_{u}\), or when they disagree with weak support (\textless{} $\tau$) while \(c_{i}^{V}\) $\geq$ \(\tau_{u}\). Conversely, strong cross-modal disagreement (max(\(c_{i}^{V}\), \(c_{i}^{D}\)) $\geq$ $\tau$) or low VLM confidence (\(c_{i}^{V}\) \textless{} \(\tau_{u}\)) triggers review. Eligible candidates are ranked by ascending \(c_{i}^{V}\), reviewing at most B = 8 candidates per image to bound inference cost.

For each selected candidate, the system submits the query image, native-resolution local view \(x_{i}\), retrieved visual--language exemplars \(E_{q}\), and competing grades (\(y_{i}^{V}\) vs. \(y_{i}^{D}\)) to the VLM. Verification operationalizes counterfactual reasoning into an evidence falsification test: the VLM must explicitly compare visual evidence for roof-covering loss against localized structural collapse (verifying roof-plane discontinuity, truss collapse, or internal structural exposure) and output the final grade, supporting image evidence, reasons why the competing hypothesis is weaker, and any unobservable attributes, thereby curbing overconfidence.

\section{Experiments}
\label{sec:experiments}

We evaluate end-to-end damage mapping, instance-level damage grading, and component ablation with all model weights frozen. Figure~\ref{fig:qualitative} links qualitative predictions to local observation and verification evidence.

\subsection{Experimental Setup}
\label{sec:setup}

\smallskip
\noindent \textbf{Datasets and Comparison Protocol.} Experiments are conducted on bi-temporal pre-/post-disaster satellite imagery from xBD~\cite{ref01} (933 test image pairs) and uni-temporal post-disaster UAV imagery from RescueNet~\cite{ref02} (450 test images). Additionally, 1,156 cropped building instances are extracted from the RescueNet evaluation split to assess instance-level damage grading in isolation from localization variance. All evaluation splits have zero spatial overlap with BDVL-KB. While xBD provides temporal references of structural change, RescueNet requires direct inference from post-disaster morphology alone; together, they span diverse platforms, spatial scales, and temporal availability. Non-building categories in RescueNet are merged into background, while buildings retain four damage grades: No Damage, Minor Damage, Major Damage, and Destroyed. All VLM and visual tool weights in EliA remain frozen throughout inference. We compare EliA against fixed-prompt SAM 3~\cite{ref36}, GeoDisaster~\cite{ref05}, OpenEarthAgent~\cite{ref44}, RAPID~\cite{ref45}, and RS-Agent~\cite{ref08}, and evaluate EliA across three VLM controllers: DeepSeek-V4.1-Flash~\cite{ref46}, Claude Opus 5~\cite{ref47}, and GPT-6.1 Sol~\cite{ref48}. All competing agent baselines are adapted to the building damage assessment task based on their official open-source workflows under identical runtime environments, with all reported numbers averaged over three independent runs. Instance grading and incremental ablation studies uniformly adopt GPT-6.1 Sol~\cite{ref48} to isolate task capability and component contributions under a fixed controller.

\smallskip
\noindent \textbf{Evaluation Metrics.} Following the xView2 evaluation protocol~\cite{ref01}, localization F1 (\(F_{1}^{loc}\)) merges all four building classes into binary foreground; damage F1 (\(F_{1}^{dam}\)) computes the harmonic mean of per-class F1 scores over ground-truth building pixels; and overall F1 (\(F_{1}^{overall}\)) combines them as 0.3 \(F_{1}^{loc}\) + 0.7 \(F_{1}^{dam}\). Mean Intersection-over-Union (mIoU) is the arithmetic mean of IoU across the four building damage classes, excluding background. Instance-level experiments report per-class recall (accuracy within each ground-truth grade) and overall instance accuracy (Acc). All metrics are reported as percentages (\%), with absolute gains expressed in percentage points (pp).

\begin{table}[htbp]
\caption{End-to-end quantitative comparison on xBD (bi-temporal satellite) and RescueNet (uni-temporal UAV) benchmarks (\%). Bold indicates the best result in each column.}
\label{tab:end_to_end}
\centering
\small
\setlength{\tabcolsep}{7pt}
\renewcommand{\arraystretch}{1.08}
\begin{tabular}{@{}p{2.05in}*{4}{c}@{}}
\toprule
\multicolumn{5}{c}{\textbf{xBD}} \\
\midrule
Method & \(F_1^{\mathrm{loc}}\) & \(F_1^{\mathrm{dam}}\) & \(F_1^{\mathrm{overall}}\) & mIoU \\
\midrule
SAM 3~\cite{ref36} & 44.3 & 16.3 & 24.7 & 14.3 \\
GeoDisaster~\cite{ref05} & 61.5 & 28.0 & 38.1 & 23.3 \\
OpenEarthAgent~\cite{ref44} & 38.9 & 12.1 & 20.1 & 10.4 \\
RAPID~\cite{ref45} & 56.7 & 22.6 & 32.8 & 19.6 \\
RS-Agent~\cite{ref08} & 48.0 & 21.3 & 29.3 & 17.4 \\
\textbf{EliA\hspace*{0.2em}(DeepSeek-V4.1-Flash~\cite{ref46})} & 73.2 & 36.9 & 47.8 & 32.2 \\
\textbf{EliA (Claude Opus 5~\cite{ref47})} & \underline{74.7} & \underline{43.8} & \underline{53.1} & \underline{35.9} \\
\textbf{EliA (GPT-6.1 Sol~\cite{ref48})} & \textbf{75.1} & \textbf{47.6} & \textbf{55.9} & \textbf{39.6} \\
\midrule
\multicolumn{5}{c}{\textbf{RescueNet}} \\
\midrule
Method & \(F_1^{\mathrm{loc}}\) & \(F_1^{\mathrm{dam}}\) & \(F_1^{\mathrm{overall}}\) & mIoU \\
\midrule
SAM 3~\cite{ref36} & 65.5 & 23.4 & 36.0 & 22.3 \\
GeoDisaster~\cite{ref05} & 73.8 & 35.6 & 47.1 & 30.6 \\
OpenEarthAgent~\cite{ref44} & 66.7 & 27.8 & 39.5 & 24.7 \\
RAPID~\cite{ref45} & 76.0 & 39.8 & 50.7 & 34.4 \\
RS-Agent~\cite{ref08} & 68.4 & 17.1 & 32.5 & 20.3 \\
\textbf{EliA\hspace*{0.2em}(DeepSeek-V4.1-Flash~\cite{ref46})} & \underline{83.0} & \underline{47.6} & \underline{58.2} & \underline{41.5} \\
\textbf{EliA (Claude Opus 5~\cite{ref47})} & 78.4 & 37.9 & 50.1 & 33.6 \\
\textbf{EliA (GPT-6.1 Sol~\cite{ref48})} & \textbf{85.3} & \textbf{51.2} & \textbf{61.4} & \textbf{45.3} \\
\bottomrule
\end{tabular}
\end{table}

\subsection{End-to-End and Multi-VLM Evaluation}
\label{sec:end_to_end}

\smallskip
\noindent \textbf{End-to-End Performance and Multi-VLM Behavior.} As shown in Table~\ref{tab:end_to_end}, EliA (GPT-6.1 Sol) achieves the highest score across all metrics on both datasets. Compared with the strongest external baseline on xBD (GeoDisaster~\cite{ref05}), EliA improves \(F_{1}^{loc}\), \(F_{1}^{dam}\), and mIoU by 13.6, 19.6, and 16.3 pp, respectively, elevating \(F_{1}^{overall}\) from 38.1\% to 55.9\% (+17.8 pp). On RescueNet, relative to the strongest external baseline RAPID~\cite{ref45}, EliA improves \(F_{1}^{loc}\), \(F_{1}^{dam}\), and mIoU by 9.3, 11.4, and 10.7 pp (reaching 61.4\% \(F_{1}^{overall}\)), demonstrating simultaneous gains in spatial building coverage and fine-grained damage discrimination. 

Evaluations across different VLM controllers further reveal an interaction between backbone capabilities and observation modalities: while DeepSeek-V4.1-Flash~\cite{ref46} already surpasses all external baselines across every metric on both benchmarks, Claude Opus 5~\cite{ref47} attains higher damage F1 on bi-temporal xBD (43.8\% vs. 36.9\%), which demands cross-temporal relational comparison and pseudo-change exclusion, but trails DeepSeek on uni-temporal RescueNet (37.9\% vs. 47.6\%), which relies heavily on dense proposal recall and fine-grained fracture perception without pre-disaster references. Thus, while EliA supports multiple VLM backbones, the relative ranking of specific controllers depends on the underlying sensing modality and cannot be directly extrapolated from a single benchmark.

\smallskip
\noindent \textbf{Qualitative Segmentation and White-Box Reasoning Analysis.} In Figure~\ref{fig:qualitative} (top), competing baselines frequently miss localized roof breaches under global encoding compression and misclassify damaged structures as intact (e.g., GeoDisaster~\cite{ref05}, OpenEarthAgent~\cite{ref44}, and RS-Agent~\cite{ref08} in Scene I), or confuse scattered perimeter debris with total destruction (e.g., GeoDisaster~\cite{ref05} and RAPID~\cite{ref45} in Scene II). For target \(b_{1}\) (Figure~\ref{fig:qualitative}a), progressive dynamic visual capture extracts local view \(x_{1}\) to preserve exposed wooden roof sheathing and small cavity cues, enabling the four-stage chain to verify ridge continuity, rule out shadow/glare explanations, and adjudicate Minor Damage. For target \(b_{2}\) (Figure~\ref{fig:qualitative}b), the initial VLM pass underestimates \(b_{2}\) as Minor Damage (\(y_{2}^{V}\) = Minor, \(c_{2}^{V}\) = 0.58), whereas frozen DINOv3 prototype support peaks at Major Damage (\(q_{2}^{D}\)(Major) = 0.69 $\geq$ $\tau$), triggering the disagreement gate (\(r_{2}\) = 1) and counterfactual verification to confirm roof-plane discontinuity and internal truss exposure.

\begin{table}[htbp]
\caption{Four-grade classification results on 1,156 cropped building instances from RescueNet (\%). Per-grade columns report class-wise recall within each ground-truth category, and Acc denotes overall instance accuracy.}
\label{tab:instance}
\centering
\small
\setlength{\tabcolsep}{7pt}
\renewcommand{\arraystretch}{1.1}
\begin{tabular}{@{}p{1.48in}*{5}{c}@{}}
\toprule
Method & \shortstack{No\\Damage} & \shortstack{Minor\\Damage} & \shortstack{Major\\Damage} & \shortstack{De-\\stroyed} & Acc (\%) \\
\midrule
SAM 3~\cite{ref36} & 61.10 & 44.30 & 52.98 & 32.77 & 49.57 \\
GeoDisaster~\cite{ref05} & 74.14 & 53.48 & \underline{63.10} & 53.62 & 62.72 \\
OpenEarthAgent~\cite{ref44} & 73.00 & 39.87 & 25.60 & 51.06 & 52.60 \\
RAPID~\cite{ref45} & \underline{80.09} & \underline{73.10} & 54.76 & \underline{57.45} & \underline{69.90} \\
RS-Agent~\cite{ref08} & 64.76 & 48.10 & 41.07 & 48.51 & 53.46 \\
\textbf{EliA (GPT-6.1 Sol)} & \textbf{93.59} & \textbf{78.16} & \textbf{65.48} & \textbf{71.06} & \textbf{80.71} \\
\bottomrule
\end{tabular}
\end{table}

\subsection{Instance-Level Damage Grading}
\label{sec:instance}

To isolate semantic damage grading from spatial localization variance, Table~\ref{tab:instance} evaluates four-grade classification on 1,156 identical building crops from RescueNet. EliA achieves an overall accuracy of 80.71\%, outperforming the strongest baseline RAPID~\cite{ref45} by 10.81 pp and achieving the highest recall across all four categories: relative to the best external result in each column, EliA improves No Damage, Minor Damage, Major Damage, and Destroyed class-wise recall by 13.50, 5.06, 2.38, and 13.61 pp, respectively, spanning both intact structures and severe/intermediate grades. Meanwhile, Major Damage remains the most challenging category (65.48\%), as it requires simultaneously recognizing an identifiable building structure and localized structural failure---highlighting the intrinsic overhead ambiguity between extensive surface shingle loss and localized structural collapse.

\begin{table}[htbp]
\caption{Incremental component ablation on xBD (bi-temporal) and RescueNet (uni-temporal) benchmarks (\%). All agent variants use GPT-6.1 Sol as the VLM controller, cumulatively adding each mechanism row by row.}
\label{tab:ablation}
\centering
\small
\setlength{\tabcolsep}{7pt}
\renewcommand{\arraystretch}{1.08}
\begin{tabular}{@{}p{2.05in}*{4}{c}@{}}
\toprule
\multicolumn{5}{c}{\textbf{xBD}} \\
\midrule
Method & \(F_1^{\mathrm{loc}}\) & \(F_1^{\mathrm{dam}}\) & \(F_1^{\mathrm{overall}}\) & mIoU \\
\midrule
SAM 3~\cite{ref36} & 44.3 & 16.3 & 24.7 & 14.3 \\
VLM + SAM 3 & 58.3 & 30.2 & 38.6 & 24.0 \\
+ BDVL-KB & 69.0 & 36.2 & 46.0 & 30.4 \\
+ Progressive Capture and 4-Stage Reasoning & \textbf{75.1} & 42.9 & 52.6 & 36.4 \\
+ Counterfactual Verification (Full EliA) & \textbf{75.1} & \textbf{47.6} & \textbf{55.9} & \textbf{39.6} \\
\midrule
\multicolumn{5}{c}{\textbf{RescueNet}} \\
\midrule
Method & \(F_1^{\mathrm{loc}}\) & \(F_1^{\mathrm{dam}}\) & \(F_1^{\mathrm{overall}}\) & mIoU \\
\midrule
SAM 3~\cite{ref36} & 65.5 & 23.4 & 36.0 & 22.3 \\
VLM + SAM 3 & 72.8 & 31.3 & 43.8 & 28.1 \\
+ BDVL-KB & 78.9 & 40.8 & 52.2 & 35.7 \\
+ Progressive Capture \& 4-Stage Reasoning & 83.1 & 44.2 & 55.9 & 38.9 \\
+ Counterfactual Verification (Full EliA) & \textbf{85.3} & \textbf{51.2} & \textbf{61.4} & \textbf{45.3} \\
\bottomrule
\end{tabular}
\end{table}

\subsection{Component Ablation}
\label{sec:ablation}

As shown in Table~\ref{tab:ablation}, incorporating BDVL-KB into the VLM + SAM 3 baseline increases \(F_{1}^{overall}\) by 7.4 and 8.4 pp and mIoU by 6.4 and 7.6 pp on xBD and RescueNet, confirming that visual--language aligned retrieval context supplies effective pixel-grounded references across observation regimes.

Adding progressive dynamic visual capture and four-stage reasoning further improves \(F_{1}^{loc}\) by 6.1 and 4.2 pp and \(F_{1}^{dam}\) by 6.7 and 3.4 pp on xBD and RescueNet, validating the transition from global scene priors to local structural refocusing for anomaly verification.

Finally, introducing DINOv3 prototype support and VLM counterfactual verification elevates \(F_{1}^{dam}\) from 42.9\% to 47.6\% (+4.7 pp) on xBD and from 44.2\% to 51.2\% (+7.0 pp) on RescueNet, while improving mIoU by 3.2 and 6.4 pp. Rather than replacing the VLM with raw DINOv3 similarity, conflict gating pinpoints disputed candidates and enforces image-grounded hypothesis falsification at ambiguous grade boundaries.

\section{Conclusion}
\label{sec:conclusion}

This work investigates training-free visual reasoning in multimodal foundation models and introduces EliA, a vision-language agent for high-resolution remote sensing building damage assessment. EliA transforms black-box single-pass mapping into a closed-loop Plan--Reason--Execute--Verify cognitive process via three synergistic mechanisms: (1) a Building-Damage Visual--Language Knowledge Base (BDVL-KB) that anchors abstract engineering concepts to observable image textures; (2) coordinate-guided progressive visual capture and four-stage evidence reasoning to mitigate fine-grained semantic loss in megapixel encoding; and (3) DINOv3-disagreement-driven VLM counterfactual verification that uses contrastive hypothesis testing to challenge language-prior biases, coupled with dual-stage SAM 3 segmentation to form a mutually constraining closed loop.

Extensive experiments on xBD, RescueNet, and 1,156 cropped building instances demonstrate that, with all foundation model weights frozen, EliA simultaneously improves building localization and fine-grained damage grading while supporting multiple VLM controllers. Our findings establish that grounding grading criteria in visual knowledge, supplementing local evidence via active observation, and rectifying judgments through competing hypothesis falsification constitute an effective pathway for eliciting domain-specific visual reasoning. This work provides a traceable and extensible paradigm for high-resolution disaster imagery interpretation, advancing building damage assessment agents toward closed-loop, trustworthy emergency decision support systems.

\section*{LLM Usage Statement}
OpenAI Codex assisted with editing and refining author-produced material concerning the manuscript text; related work and citations; code and implementation; experimental design, execution, and analysis; figures, diagrams, and other visual materials; and data preparation, including synthetic data, dataset creation, and annotation. Codex was also used to convert the author-provided manuscript into LaTeX and apply the CVPR 2027 template, including formatting text, equations, tables, figures, and references. It was not used to obtain reviewer-style feedback or to generate research ideas, hypotheses, claims, or conclusions. The authors retain responsibility for verifying the final submission and all scientific content.

\end{document}